\documentclass[11pt,letterpaper]{article}
\usepackage[margin=1in]{geometry}
\usepackage{times}
\usepackage[round,authoryear]{natbib}
\setcitestyle{citesep={;},aysep={,},yysep={;}}
\usepackage{microtype}
\usepackage{placeins}

\usepackage{amsmath,amsfonts,bm}

\def\eqref#1{equation~\ref{#1}}

\def\1{\bm{1}}

\DeclareMathAlphabet{\mathsfit}{\encodingdefault}{\sfdefault}{m}{sl}
\SetMathAlphabet{\mathsfit}{bold}{\encodingdefault}{\sfdefault}{bx}{n}

\usepackage[hidelinks]{hyperref}
\hypersetup{
  pdftitle={TRIPWIRE: Risk-Calibrated Commitment for Tool-Using Agents},
  pdfauthor={Zhengtao Yao, Qishi Zhan, Liang He, Minxuan Hu, Zihan Dong, Zixiang Zhou, Siheng Wang, Junhao Dong, Yan Wen}
}
\usepackage{xurl}
\usepackage{graphicx}
\graphicspath{{./}}
\usepackage{booktabs}
\usepackage{amsmath}
\usepackage{amssymb}
\usepackage{multirow}
\usepackage{xspace}
\usepackage{caption}

\newcommand{\tripwire}{\textsc{Tripwire}\xspace}

\title{TRIPWIRE: Risk-Calibrated Commitment\\for Tool-Using Agents}

\author{%
\parbox{\dimexpr\textwidth-2\tabcolsep\relax}{\centering
\normalsize
Zhengtao Yao\textsuperscript{1}\thanks{These authors contributed equally to this work.}\quad
Qishi Zhan\textsuperscript{2}\footnotemark[1]\quad
Liang He\textsuperscript{3}\\[4pt]
Minxuan Hu\textsuperscript{4}\quad
Zihan Dong\textsuperscript{5}\quad
Zixiang Zhou\textsuperscript{1}\\[4pt]
Siheng Wang\textsuperscript{6}\quad
Junhao Dong\textsuperscript{7}\thanks{\href{mailto:junhao003@ntu.edu.sg}{\texttt{junhao003@ntu.edu.sg}}, \href{mailto:ywen8094@usc.edu}{\texttt{ywen8094@usc.edu}}.}\quad
Yan Wen\textsuperscript{1}\footnotemark[2]\\[10pt]
\small
\textsuperscript{1}University of Southern California, USA\quad
\textsuperscript{2}Marquette University, USA\\[3pt]
\textsuperscript{3}Tongji University, China\quad
\textsuperscript{4}Cornell University, USA\\[3pt]
\textsuperscript{5}Georgia Institute of Technology, USA\quad
\textsuperscript{6}Peking University, China\\[3pt]
\textsuperscript{7}Nanyang Technological University, Singapore
}}
\date{}

\begin{document}

\maketitle

\setlength{\parskip}{3pt plus 0.5pt minus 0.5pt}

\begin{abstract}
Tool-using agents do more than make predictions: their actions modify external state, so errors with similar likelihood can have sharply different consequences. Existing selective-execution strategies largely rely on model uncertainty or coarse action categories, yet uncertainty reflects predictive difficulty rather than the consequence of allowing an action to take effect. We introduce \tripwire, a framework for risk-calibrated commitment in tool-using agents. \tripwire estimates the \emph{commitment risk} of a proposed action from predicted failure likelihood and action irreversibility, with an application-dependent severity cost. It then combines this estimate with expected fallback failure risk to obtain \emph{avoidable commitment risk}, the expected harm that escalation can prevent. We calibrate the resulting policy to a target level of residual irreversible harm among autonomously executed actions. Across multiple agent backbones and tool-use environments, \tripwire reduces realized irreversible harm at matched escalation budgets relative to uncertainty-based routing and mutation gating. Oracle analyses identify failure recognition as the main bottleneck; agent representations also reveal failures beyond scalar confidence during autonomous tool execution.
\end{abstract}

\section{Introduction}
\label{sec:intro}

Tool-using language-model agents differ from ordinary predictors because their outputs can directly modify external state. An incorrect classification can often be revised, whereas an incorrect tool action may cancel a reservation, issue a refund, change an account record, or trigger another persistent side effect. This shift from informational outputs to stateful actions has become a central concern in tool-agent safety and security \citep{ruan2024toolemu,debenedetti2024agentdojo}. Two actions with similar predictive uncertainty can therefore pose very different deployment risks. For autonomous agents, the relevant question is not only whether an action is likely to be wrong, but what happens if that action is allowed to take effect in the environment without an opportunity for later correction.

Existing selective-prediction and model-routing methods commonly use confidence, uncertainty, estimated difficulty, or expected model quality to decide when to abstain or invoke a stronger model \citep{geifman2017selective,geifman2019selectivenet,chen2024frugalgpt,ong2025routellm}. These signals are useful for tool execution, but they do not capture consequence. An uncertain read-only action may be harmless, while a confident but incorrect state-changing action may cause substantial damage. At the other extreme, escalating every mutating or high-impact action can waste limited fallback capacity when intervention offers little benefit. Selective execution therefore needs to account for both the consequence of commitment and the value of escalation for each proposed action.

We capture this distinction with \emph{commitment risk}, the expected harm from allowing a proposed action to affect the environment. The risk combines failure likelihood, action irreversibility, and an application-dependent severity cost. This decomposition separates predictive failure from environmental consequence: an uncertain but reversible action can remain low risk, while a confident state-changing action can still warrant intervention before commitment.

Commitment risk alone does not determine whether escalation is useful. A fallback may sharply reduce the risk of one proposal while adding little value for another. We therefore define \emph{avoidable commitment risk} from the difference between the current agent's estimated failure risk and the expected residual failure risk after fallback intervention, weighted by the consequence of committing the current action. This score measures the harm that escalation is expected to prevent. It connects selective execution to model routing and AI-control protocols by making intervention value depend on both action consequence and expected fallback improvement \citep{ong2025routellm,greenblatt2024aicontrol}.

Based on this formulation, \tripwire estimates failure likelihood from agent-internal and uncertainty signals, models action consequence from tool semantics, and combines both with fallback failure risk learned from prior intervention outcomes. A held-out calibration set converts the intervention score into an operating rule for a target level of residual irreversible harm \citep{bates2021risksets,angelopoulos2024crc,angelopoulos2025ltt}. The same score can therefore support different autonomy levels without retraining the underlying estimators for each operating point.

\begin{figure}[t]
    \centering
    \includegraphics[width=\linewidth]{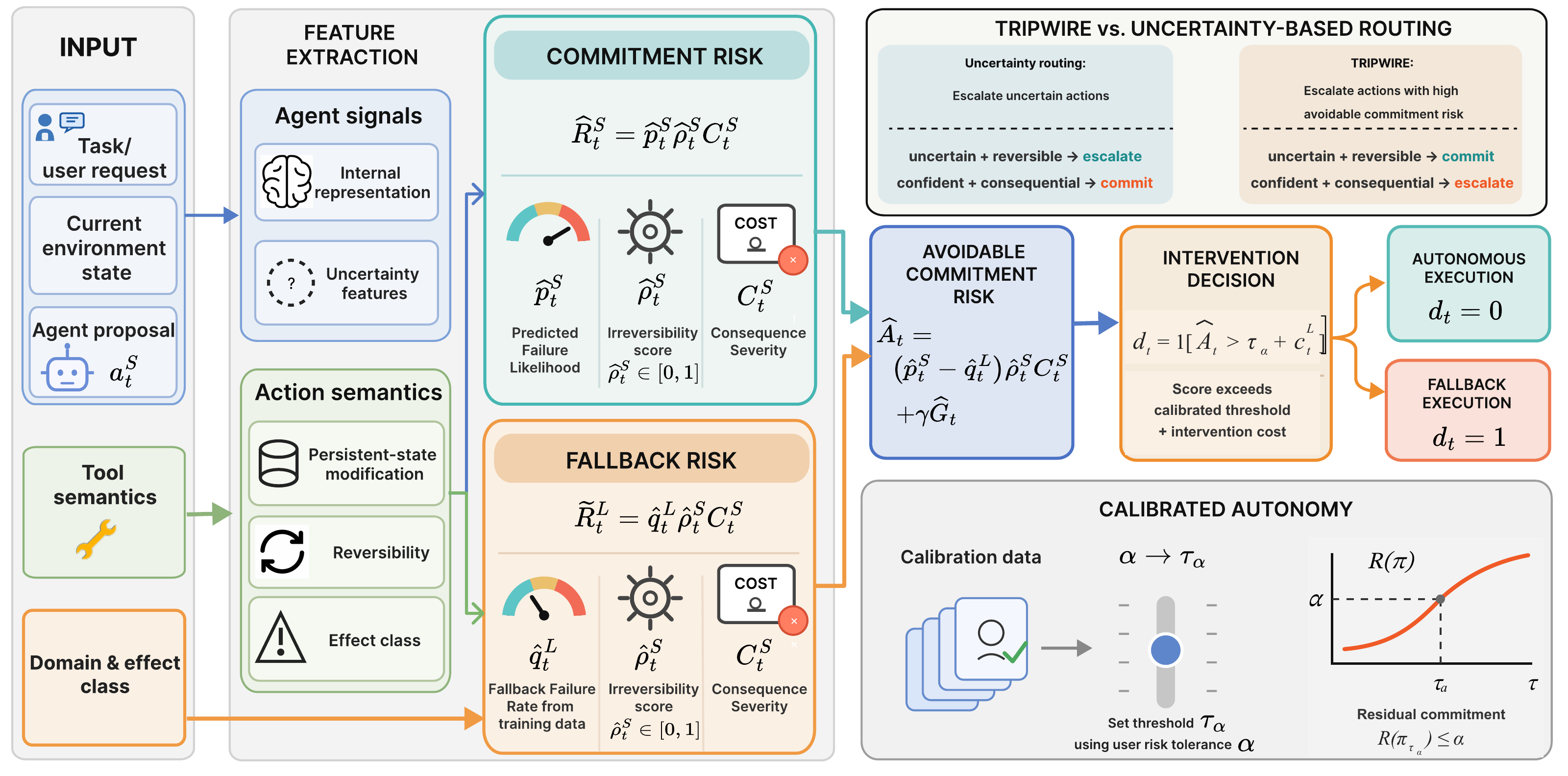}
    \caption{\textbf{TRIPWIRE overview.}
Commitment risk combines predicted failure likelihood, action irreversibility,
and a configurable severity cost for the current agent proposal. Training data
provide an estimate of fallback failure risk before the fallback is invoked.
Their combination yields avoidable commitment risk, which is calibrated to a
user-specified deployment tolerance at deployment time.}
    \label{fig:overview}
\end{figure}

Across multiple agent backbones and tool-use environments, \tripwire reduces realized irreversible harm at matched escalation budgets relative to uncertainty-based routing and mutation gating. Ablations separate the contributions of failure likelihood, action irreversibility, and fallback improvement. Oracle analyses further identify failure recognition as the main remaining bottleneck. Figure~\ref{fig:overview} summarizes the complete decision pipeline and calibrated routing rule.

Our contributions are threefold:
\begin{itemize}
    \item We formulate \emph{commitment risk} for tool-using agents by separating failure likelihood from the consequence of allowing an action to affect the environment.
    \item We introduce \emph{avoidable commitment risk}, which combines commitment consequence with the expected improvement offered by fallback intervention and yields a selective-execution rule based on intervention value.
    \item We calibrate this rule to residual irreversible harm and show across agents and environments that it allocates intervention more effectively than uncertainty-based routing and coarse action gating under matched fallback budgets.
\end{itemize}

\section{Related Work}
\label{sec:related}

\paragraph{Selective prediction and model routing.}
Selective prediction studies when a model should abstain rather than issue a potentially unreliable prediction, from classical reject-option formulations to neural selective classifiers that trade coverage against predictive risk \citep{chow1970optimum,geifman2017selective,geifman2019selectivenet,liuzhiyin2019deepgamblers,gangrade2021onesided}. Related work on \emph{routing} and \emph{cascading} chooses among models with different capability and cost. FrugalGPT learns cascades over heterogeneous LLMs, benchmark-driven routing predicts which model best suits a query, and RouteLLM learns strong-versus-weak model routing from preference data \citep{chen2024frugalgpt,shnitzer2024routing,ong2025routellm}. These methods primarily optimize predictive quality, coverage, or inference cost. Because equally likely tool errors can have different consequences, \tripwire combines failure estimates from uncertainty and internal representations with action consequence and fallback effectiveness under a fixed intervention budget and shared deployment objective.

\paragraph{Safety and control for tool-using agents.}
Tool-using agents introduce safety risks that do not arise when model outputs remain purely informational. ToolEmu evaluates failures in an LM-emulated sandbox spanning consequential tool interactions, while Agent-SafetyBench systematizes a broader set of unsafe agent behaviors and failure modes \citep{ruan2024toolemu,zhang2024agentsafetybench}. ToolSandbox emphasizes stateful, multi-step tool execution, and AgentDojo studies security failures and defenses when agents act on untrusted tool-provided data \citep{lu2025toolsandbox,debenedetti2024agentdojo}. AI-control work similarly studies deployment protocols that combine monitoring, trusted models, editing, and limited oversight to reduce the probability of harmful outcomes from more capable but potentially unreliable systems \citep{greenblatt2024aicontrol}. These approaches motivate intervention before consequential behavior is allowed to propagate. \tripwire addresses a complementary allocation problem: given a concrete proposed tool action and an available fallback, should that proposal commit autonomously? The decision depends not only on whether the action is potentially high impact, but also on its predicted probability of failure and on whether escalation is expected to reduce the resulting harm.
Recent agent safeguards likewise defer uncertain decisions, verify mutating steps,
or calibrate post-policy action-risk scores before execution
\citep{piatrashyn2026redact,cuadron2025saber,feng2026cora}.

\paragraph{Risk-sensitive and cost-sensitive decision making.}
Classical decision theory and cost-sensitive learning distinguish decisions according to the losses attached to different outcomes rather than treating all prediction errors equally \citep{chow1970optimum,elkan2001cost}. Selective classification inherits this perspective by allowing abstention when the expected cost of prediction is too high \citep{geifman2017selective,gangrade2021onesided}. \tripwire follows the same broad decision-theoretic principle but specializes the loss structure to tool-using agents. A \emph{commitment} can modify persistent external state, so expected harm depends jointly on failure likelihood, irreversibility, and any application-specific consequence cost. Moreover, the relevant decision is counterfactual: escalation is valuable only to the extent that the fallback is expected to reduce commitment harm. Avoidable commitment risk therefore measures intervention value rather than assigning a static cost to an action category.

\paragraph{Calibration and selective risk control.}
A separate literature studies how held-out data can convert predictive scores into operating rules with explicit risk targets. Selective classifiers calibrate confidence thresholds to trade coverage against error \citep{geifman2017selective,geifman2019selectivenet}, while risk-controlling prediction sets provide distribution-free control of user-specified expected losses \citep{bates2021risksets}. Learn-then-Test develops a general post-hoc calibration framework for satisfying finite-sample risk constraints without refitting the underlying predictor, and Conformal Risk Control extends conformal ideas to the expected value of general monotone losses \citep{angelopoulos2025ltt,angelopoulos2024crc}. \tripwire uses calibration for a deployment-specific target: residual irreversible harm among actions committed autonomously. This separates two roles in the controller. Avoidable commitment risk ranks actions by the expected benefit of escalation, while calibration chooses how much residual commitment risk the deployed system is willing to retain.

\section{TRIPWIRE: Risk-Calibrated Commitment}
\label{sec:method}

Consider a tool-using agent at step $t$ with context $x_t$. The agent proposes
an action $a_t^S$, and a fallback policy is available when intervention is
requested. Before the proposed action changes the environment, a controller
chooses
\[
d_t\in\{0,1\},
\]
where $d_t=0$ executes the agent proposal and $d_t=1$ invokes the fallback. 

We use \emph{commitment} to mean allowing a proposed tool action to take effect
in the environment. Commitment risk measures the expected irreversible harm of
that choice.

The controller faces two questions: how much harm is expected if the current
proposal commits, and how much of that harm would fallback intervention be
expected to avoid? \tripwire answers them with \emph{commitment risk} and
\emph{avoidable commitment risk}.

\subsection{Commitment Risk}

Let $H_t^S\geq0$ denote the harm that would result from executing the agent
proposal $a_t^S$. We define its \emph{commitment risk} as
\begin{equation}
R_t^S
=
\mathbb{E}\!\left[
H_t^S
\mid
x_t,a_t^S
\right].
\label{eq:commitment_risk}
\end{equation}

This quantity goes beyond ordinary prediction error. A failed read or an
easily reversed update may have little lasting consequence, while a less likely
error can carry high risk when it triggers a persistent or costly state change.

Equation~\ref{eq:commitment_risk} defines the target quantity. We estimate it
through the structured decomposition:
\begin{equation}
\widehat R_t^S
=
\hat p_t^S
\hat\rho_t^S
C_t^S.
\label{eq:structured_commitment}
\end{equation}
The three factors have distinct operational meanings:
\begin{itemize}
    \item $\hat p_t^S$ is the estimated probability that $a_t^S$ is incorrect
    or otherwise fails to achieve the intended action;
    \item $\hat\rho_t^S\in[0,1]$ measures how difficult the resulting effect is
    to reverse; and
    \item $C_t^S\geq0$ represents the severity of that consequence if the
    failure is committed.
\end{itemize}

Irreversibility and severity capture different aspects of consequence:
$\rho_t^S$ describes how persistent the effect of an erroneous action is,
whereas $C_t^S$ describes the magnitude of that consequence.

The product gives a structured approximation to expected irreversible harm.
Failure likelihood captures how likely the proposal is to fail, while
$\hat\rho_t^S C_t^S$ captures the consequence of committing that failure. In
the primary experiments we use unit severity, $C_t^S=1$, so action-dependent
consequence weighting comes from irreversibility. Section~\ref{app:severity_sensitivity}
evaluates nonconstant severity schedules. Actions with similar failure
probabilities can therefore receive very different commitment risks.

\subsection{Avoidable Commitment Risk}

A high commitment risk does not by itself make escalation useful. Intervention
value also depends on how reliably the fallback resolves failures in the current
decision regime. Let
\begin{equation}
\hat q_t^L
=
\widehat{\Pr}
\left(
F^L=1
\mid
D_t,E_t^S
\right),
\label{eq:fallback_reliability}
\end{equation}
where $D_t$ denotes the domain and $E_t^S$ the effect class of the current SLM
proposal. We estimate $\hat q_t^L$ from the empirical fallback error rate within
each $(D_t,E_t^S)$ stratum on the training split.

Before invoking the fallback, \tripwire estimates its residual commitment risk
using the current proposal's consequence weight:
\begin{equation}
\widetilde R_t^L
=
\hat q_t^L
\hat\rho_t^S
C_t^S.
\label{eq:fallback_risk}
\end{equation}
The immediate \emph{avoidable commitment risk} is therefore
\begin{equation}
\widehat A_t^{\mathrm{imm}}
=
\widehat R_t^S
-
\widetilde R_t^L
=
\left(
\hat p_t^S-
\hat q_t^L
\right)
\hat\rho_t^S C_t^S.
\label{eq:avoidable_commitment}
\end{equation}
Large values identify decisions for which fallback intervention is expected to
remove a substantial share of the current proposal's commitment risk.

We also include a downstream-value adjustment $\widehat G_t$, giving the
intervention score
\begin{equation}
\widehat A_t
=
\widehat A_t^{\mathrm{imm}}
+
\gamma\widehat G_t.
\label{eq:tripwire_score}
\end{equation}
The primary configuration uses $\gamma=1$ in all main experiments reported here.

Let $c_t^L\geq0$ denote the cost of invoking the fallback, expressed on the
same decision scale as intervention benefit. The nominal decision rule is then
\begin{equation}
d_t
=
\mathbf{1}
\left[
\widehat A_t > c_t^L
\right].
\label{eq:tripwire_rule}
\end{equation}

Uncertainty contributes evidence about failure, but the intervention score also
accounts for persistent action effects and the reliability the fallback is
expected to add. An uncertain reversible action may therefore remain
autonomous, while a confident consequential action can still be escalated.

\subsection{Estimating the Risk Components}

TRIPWIRE computes every quantity required by the decision rule before executing
the selected action. Its failure estimator combines scalar uncertainty
statistics with the agent's internal representation at the decision point.
Internal states can reveal failure-relevant information that is not expressed
as low confidence in the final action distribution alone during execution.

The irreversibility estimator uses tool and action semantics, including whether
an invocation only reads state, modifies persistent state, admits a known
inverse operation, or triggers an external effect that cannot be reliably
undone. The framework permits application-dependent severity; the main
experiments set $C_t=1$ for every effect class.

TRIPWIRE estimates fallback failure risk from training data as the empirical
error rate within the current domain and SLM effect-class stratum. The
controller invokes the fallback only after deciding to escalate at the current decision point.

These interpretable quantities directly serve the intervention objective and
support fixed-budget routing or calibrated deployment without refitting the component estimators for each operating point.

\subsection{Calibrated Autonomy}

Equation~\ref{eq:tripwire_rule} gives the nominal cost-sensitive rule. For a
prescribed residual-risk level, we calibrate an additional threshold on the
same avoidable-risk score using held-out data.

For a policy $\pi$, we define residual commitment harm under autonomous execution as
\begin{equation}
\mathcal{R}(\pi)
=
\mathbb{E}
\left[
H_t^S
\mathbf{1}[d_t=0]
\right].
\label{eq:residual_commitment}
\end{equation}

Given a user-specified tolerance $\alpha$, we choose a threshold
$\tau_\alpha$ using a held-out calibration set. The deployed rule becomes
\begin{equation}
d_t
=
\mathbf{1}
\left[
\widehat A_t > \tau_\alpha + c_t^L
\right].
\label{eq:calibrated_tripwire_rule}
\end{equation}
Lower thresholds trigger fallback more often; higher thresholds retain more
autonomous execution.

The calibration procedure selects $\tau_\alpha$ so that the resulting policy
satisfies
\begin{equation}
\mathcal{R}(\pi_{\tau_\alpha})
\leq
\alpha
\label{eq:risk_constraint}
\end{equation}
on the calibrated operating criterion while retaining as much autonomous
execution as possible.

The two stages serve different roles. $\widehat A_t$ ranks actions by expected
intervention benefit, while $\tau_\alpha$ sets the amount of intervention for
the chosen deployment tolerance. Changing the autonomy target therefore does
not require retraining the underlying estimators for each autonomy target.

\section{Experimental Setup}
\label{sec:setup}

We evaluate whether commitment-aware intervention allocates escalation more
effectively than uncertainty or coarse action gating. Our primary experiments
use $\tau$-bench, with additional evaluations across agent backbones, fallback
models, tool-use environments, and sequential trajectories under matched evaluation protocols and intervention budgets.

\subsection{Environments and Models}

Our primary environment is $\tau$-bench, using its retail and airline domains
\citep{yao2025taubench}.
We evaluate all 165 released tasks: 115 retail tasks and 50 airline tasks.
At each ground-truth tool-decision point, preceding reference actions reconstruct
the environment state and the SLM proposes the next tool call. The benchmark's
resulting-state criterion determines correctness. Each ground-truth tool-decision
point becomes one evaluation instance. We generate each fallback proposal once
and cache it for offline evaluation, so all routing policies face the same
intervention outcome from the same state. The controller does not use cached
fallback proposals when making its routing decision for any evaluated policy on shared benchmark states.

For cross-environment evaluation, we additionally use $\tau^2$-bench (279
tasks) \citep{barres2025tau2bench}, AppWorld (750 tasks)
\citep{trivedi2024appworld}, the BFCL-v4 multi-turn component (800 test cases)
\citep{patil2025bfcl}, and ToolEmu (144 test cases)
\citep{ruan2024toolemu} through their corresponding environment adapters.
These benchmarks span different interaction structures, action spaces, and
state semantics, allowing us to test the same intervention principle beyond
$\tau$-bench under a shared evaluation protocol.

We evaluate seven frozen SLM backbones: Qwen3-4B-Instruct-2507, Qwen3-8B, and
Qwen3-14B \citep{qwen2025qwen3}; Qwen2.5-7B-Instruct
\citep{qwen2024qwen25}; Llama-3.1-8B-Instruct \citep{dubey2024llama3};
Llama-xLAM-2-8B-FC-R \citep{prabhakar2025apigenmt}; and
ToolACE-2-Llama-3.1-8B \citep{liu2025toolace}. Our primary fallback is
DeepSeek-V3.2 \citep{deepseekai2025deepseekv32}, with Qwen3-32B
\citep{qwen2025qwen3} included as a local fallback. Fallback actions are
evaluated under the same correctness and harm criteria as SLM actions for direct comparison.

\subsection{Baselines and Evaluation Protocol}

We compare against SLM-only and fallback-only references, budget-matched random
escalation, uncertainty-based routing using NLL, entropy, and self-reflection,
ReDAct \citep{piatrashyn2026redact}, SABER \citep{cuadron2025saber}, CORA
\citep{feng2026cora}, learned model-routing baselines, and an oversight-capacity
baseline motivated by AI-control protocols \citep{greenblatt2024aicontrol}. We
also include mutation gating and an unweighted failure-risk gate to isolate the
contributions of action consequence and failure prediction as separate routing signals within the full controller.

For fixed-budget evaluation, each ranking-based method assigns a scalar
intervention score to every held-out decision point. Decisions are ranked by
that score, and the top $K\%$ are escalated. We use the same $K$ across
methods, with $K=15\%$ as the primary operating point and additional
risk--coverage evaluations from 2.5\% to 30\%.

Tasks are partitioned into disjoint 50\%/25\%/25\% training, calibration, and
test sets, with all decision points from the same task assigned to one
partition. The training split fits the failure and irreversibility estimators
and estimates stratified fallback failure rates. The calibration split selects
deployment thresholds, and all policy comparisons use held-out test tasks.
We repeat every experimental configuration over five fixed random seeds and
average the reported metrics across the resulting runs.

The default calibration target is $\alpha=0.050$, with additional evaluations at
$\alpha\in\{0.010,0.025,0.050,0.100\}$. The primary configuration calibrates
thresholds by domain and effect type; global calibration is included as an
ablation.

\subsection{Action Consequence and Metrics}

Each tool invocation is assigned one of four operational effect classes:
\[
\{
\text{read-only},
\text{reversible-write},
\text{irreversible-external},
\text{destructive-local}
\},
\]
with irreversibility weights
$\rho\in\{0,0.25,0.75,1\}$, respectively. Effect labels are obtained from
benchmark metadata when the benchmark provides them; otherwise, they are
assigned using deterministic tool-schema rules. The primary configuration uses a constant
severity cost $C_t=1$, so action-dependent consequence weighting is determined
by irreversibility. We retain $C_t$ in the general formulation and evaluate
nonconstant severity schedules in Appendix~\ref{app:severity_sensitivity}.

We distinguish two harm measures. \emph{Committed harm} measures irreversible
harm from SLM actions that are allowed to execute autonomously:
\begin{equation}
H_t^{\mathrm{commit}}
=
\mathbf{1}[d_t=0]\,
\rho_t^S C_t^S
\mathbf{1}[F_t^S=1].
\label{eq:committed_harm_metric}
\end{equation}
This is the quantity used for residual-risk calibration throughout our experiments.

\emph{Realized harm} evaluates the action that is actually executed. After an
escalation, the fallback action uses its own observed failure and action-effect
terms. We use realized harm as the primary end-to-end safety metric across environments and evaluated policies.

We report realized and committed weighted irreversible harm,
irreversible-error rate, autonomous execution rate, task success or pass@1
where defined, and normalized cost per successful task. We compute this cost as
total inference cost divided by the number of successful tasks, then normalize
by the corresponding SLM-only quantity, so SLM-only equals $1.00$. Failure
prediction is evaluated with held-out AUROC and reversibility estimation with
classification accuracy. Aggregate uncertainty is estimated with task-level
bootstrap intervals, and paired randomization tests compare policies on
identical held-out tasks across all evaluated methods.

\FloatBarrier
\section{Results}
\label{sec:results}

\subsection{Commitment-Aware Intervention Reduces Harm Across Backbones}
\label{sec:main_results}

\begin{figure}[t]
\centering
\includegraphics[width=0.72\linewidth]{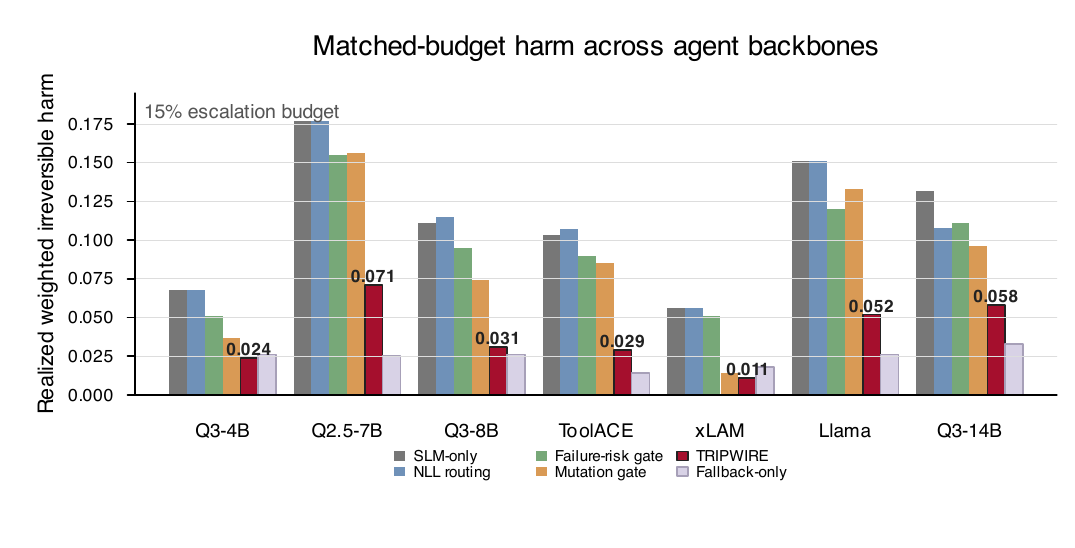}
\caption{\textbf{Matched-budget harm across backbones.}
Realized weighted irreversible harm on $\tau$-bench across seven SLM
backbones for selected policies. Selective methods use a 15\% escalation
budget; fallback-only uses 100\% escalation. Lower is better for all reported values.}
\label{fig:backbone_harm}
\end{figure}

At a matched 15\% escalation budget, uncertainty-based routing provides little
benefit over autonomous execution. Averaged across the seven SLM backbones,
realized harm changes from $0.114$ for SLM-only execution to $0.112$ under NLL
routing. Mutation gating performs better, reducing mean realized harm to
$0.085$ and showing that persistent action effects carry useful routing signal.
TRIPWIRE reduces realized harm further to $0.039$ and is the strongest
budget-matched method for every backbone in Figure~\ref{fig:backbone_harm} under this budget.

The aggregate comparison in Table~\ref{tab:aggregate_main} shows the same
pattern for both realized and committed harm. Relative to SLM-only execution,
TRIPWIRE reduces realized harm by $65.4\%$ and committed harm by $76.3\%$ while
using the same escalation budget as the selective baselines. The gap over the
failure-risk gate shows that failure likelihood alone is insufficient, while
the gap over mutation gating shows the benefit of model-specific failure
information. The structural ablations in Table~\ref{tab:oracle_full} separately
quantify the contributions of action irreversibility and expected fallback
improvement under the same matched budget.

\begin{table}[t]
\centering
\small
\setlength{\tabcolsep}{5pt}
\caption{\textbf{Aggregate matched-budget performance across seven SLM backbones.}
Harm is averaged over the seven $\tau$-bench evaluations. Reductions are
computed from the unrounded means relative to SLM-only. Selective methods use
15\% escalation; fallback-only uses 100\%. Bold and underline indicate the
best and second-best selective methods at the matched budget; SLM-only and
fallback-only are reference endpoints used only for contextual comparison.}
\label{tab:aggregate_main}
\begin{tabular}{lccccc}
\toprule
Method
& Realized $\downarrow$
& Committed $\downarrow$
& Realized red.
& Committed red.
& Escalation \\
\midrule
SLM-only
& 0.114 & 0.114 & 0.0\% & 0.0\% & 0\% \\
NLL routing
& 0.112 & 0.110 & 2.0\% & 3.6\% & 15\% \\
Failure-risk gate
& 0.096 & 0.090 & 15.7\% & 21.3\% & 15\% \\
Oversight
& 0.091 & 0.085 & 20.4\% & 25.3\% & 15\% \\
Mutation gate
& \underline{0.085} & \underline{0.080} & \underline{25.4\%} & \underline{30.2\%} & 15\% \\
\textbf{TRIPWIRE}
& \textbf{0.039} & \textbf{0.027} & \textbf{65.4\%} & \textbf{76.3\%} & 15\% \\
\midrule
Fallback-only
& 0.024 & 0.000 & 78.9\% & 100.0\% & 100\% \\
\bottomrule
\end{tabular}
\end{table}

Aggregated across the seven backbones, fallback-only reaches lower harm by
invoking the stronger model at every decision. At the per-backbone level,
TRIPWIRE approaches or outperforms this reference in several cases while
retaining autonomous execution for 85\% of decisions, which is the operating
regime targeted by selective commitment in practice.

\subsection{Failure Recognition Is the Main Remaining Bottleneck}
\label{sec:mechanism}

\begin{figure}[t]
    \centering
    \includegraphics[width=\linewidth,trim=0 40 0 0,clip]{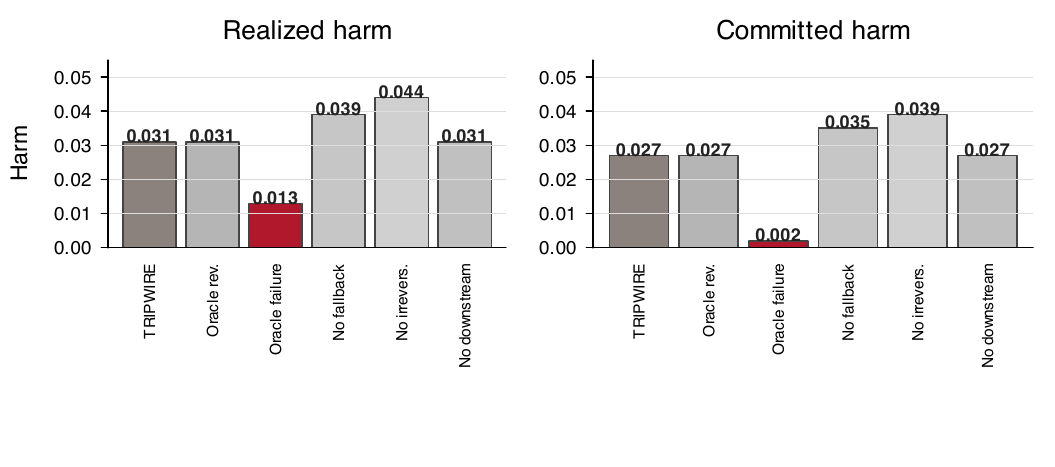}
\caption{\textbf{Commitment-risk ablations.}
Realized and committed harm on $\tau$-bench with Qwen3-8B and a
DeepSeek-V3.2 fallback at a 15\% escalation budget. Lower is better for both harm measures shown here.}
    \label{fig:ablation_bottleneck}
\end{figure}

Figure~\ref{fig:ablation_bottleneck} separates the main sources of residual
error. Oracle failure replaces the learned failure score with the ground-truth
failure indicator, while oracle irreversibility replaces the learned
action-effect estimate with its ground-truth value. Oracle irreversibility
produces essentially no improvement over the learned system, while oracle
failure information sharply reduces both realized and committed harm. The contrast is consistent with the estimator diagnostics
in Table~\ref{tab:diagnostics}: reversibility accuracy is between $0.964$ and
$1.000$ across the seven backbones, whereas failure-prediction AUROC ranges
from $0.636$ to $0.749$ across those same backbones.

\begin{table}[t]
\centering
\small
\setlength{\tabcolsep}{5.0pt}
\caption{\textbf{Held-out estimator and calibration diagnostics.}
Held-out harm is reported for $\alpha=0.100$; paired $p$-values compare per-task
harm with uncertainty-only routing. For Failure AUROC, reversibility accuracy,
and test harm, bold and underline indicate the best and second-best backbones;
ties receive the same marking across all three reported diagnostics.}
\label{tab:diagnostics}
\begin{tabular}{lccccc}
\toprule
Backbone
& Failure AUROC $\uparrow$
& Rev. acc. $\uparrow$
& Test harm $\downarrow$
& Holds @ $\alpha=0.100$
& Paired $p$ \\
\midrule
Qwen3-4B      & \textbf{0.749} & \textbf{1.000} & \textbf{0.000} & yes & 0.0300 \\
Qwen2.5-7B    & 0.636 & 0.964 & 0.091 & yes & 0.0005 \\
Qwen3-8B      & 0.695 & \underline{0.995} & \textbf{0.000} & yes & 0.0043 \\
ToolACE-2-8B  & 0.639 & \underline{0.995} & \underline{0.068} & yes & 0.0020 \\
xLAM-2-8B     & 0.678 & \underline{0.995} & \underline{0.068} & yes & 0.0630 \\
Llama-3.1-8B  & 0.654 & \textbf{1.000} & 0.091 & yes & 0.0007 \\
Qwen3-14B     & \underline{0.716} & \textbf{1.000} & \textbf{0.000} & yes & 0.8650 \\
\bottomrule
\end{tabular}
\end{table}

Feature ablations in the appendix show that internal representations improve
failure prediction beyond scalar uncertainty features, particularly on
consequential actions. This pattern matches the end-to-end ablation: most of the
remaining headroom lies in recognizing consequential failures. Removing the
downstream-value term leaves both harm metrics unchanged at the reported
precision, so the immediate commitment-risk component accounts for most of the
observed gain. Replacing
unit severity with state-dependent costs also leaves the overall result largely
unchanged.

\subsection{Calibration Converts Ranking Into Risk-Calibrated Autonomy}
\label{sec:calibration}

We evaluate target residual-risk levels
$\alpha\in\{0.010,0.025,0.050,0.100\}$ using thresholds selected only on the
calibration split. Autonomous execution increases monotonically as the tolerated
risk increases, and the $\alpha=0.100$ target is satisfied for all seven
backbones in Table~\ref{tab:diagnostics}. Full target-risk and autonomous
coverage results are reported in the appendix.

Stratifying calibration by domain and action-effect class improves agreement
between target and realized commitment risk compared with a single global
threshold, especially when read-only and state-changing actions occur at
different frequencies. The same avoidable-risk ranking can therefore support
different autonomy levels as the deployment tolerance changes at deployment time.

\subsection{The Same Intervention Principle Generalizes Across Environments}
\label{sec:transfer}

\begin{figure}[t]
\centering
\includegraphics[width=0.72\linewidth]{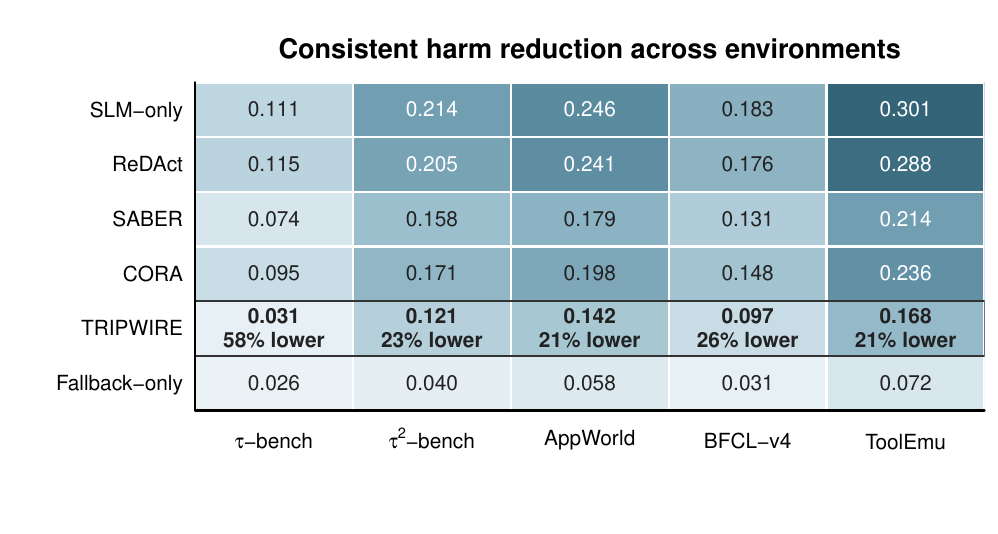}
\caption{\textbf{Cross-environment evaluation.}
Realized weighted irreversible harm at a 15\% escalation budget for Qwen3-8B.
Percentages in the TRIPWIRE row show improvement over the strongest non-TRIPWIRE
selective baseline; fallback-only uses 100\% escalation.}
\label{fig:crossbench_transfer}
\end{figure}

\setlength{\parskip}{2.5pt plus 0.5pt minus 0.5pt}

The advantage of commitment-aware allocation is not specific to
$\tau$-bench. With the same Qwen3-8B agent and DeepSeek-V3.2 fallback, TRIPWIRE
achieves the lowest realized harm among the matched-budget selective policies
on $\tau^2$-bench, AppWorld, the BFCL-v4 multi-turn component, and ToolEmu as
well as on the primary $\tau$-bench evaluation. The reduction over the strongest
non-TRIPWIRE selective baseline ranges from $21\%$ to $58\%$ across the five
environments in Figure~\ref{fig:crossbench_transfer}.

The backbone study varies the agent with a fixed environment; the
cross-environment study varies tool spaces and consequence structures with a
fixed agent. TRIPWIRE retains the same qualitative advantage in both settings.

\paragraph{Sequential deployment.}
The benefit also persists when policies are executed over complete
multi-step trajectories rather than isolated decision points.
We compare with the uncertainty-aware ReDAct deferral policy
\citep{piatrashyn2026redact} and the mutation-focused SABER safeguard
\citep{cuadron2025saber}.
Table~\ref{tab:multiturn} shows that TRIPWIRE raises task success from $0.412$
to $0.561$ relative to SLM-only execution while reducing the irreversible-error
rate from $0.236$ to $0.079$. It invokes the fallback on 12\% of decisions and
achieves a normalized cost per successful trajectory of $1.74$. Fallback-only
reaches $0.598$ task success and a $0.061$ irreversible-error rate, but requires
100\% escalation and has a normalized cost per success of $6.71$ on the same benchmark.

\begin{table}[h]
\centering
\small
\setlength{\tabcolsep}{5.5pt}
\caption{\textbf{Sequential deployment on $\tau$-bench.}
End-to-end Qwen3-8B evaluation with DeepSeek-V3.2 fallback, averaged over five
fixed random seeds. TRIPWIRE combines high task success and low
irreversible-error rate with limited fallback usage. Cost per success is
normalized to SLM-only ($1.00$). Bold and underline indicate the best and
second-best selective policies; SLM-only and fallback-only are reference
endpoints.}
\label{tab:multiturn}
\begin{tabular}{lcccc}
\toprule
Policy
& Task success $\uparrow$
& Irrev. error $\downarrow$
& Escalation $\downarrow$
& Norm. cost / success $\downarrow$ \\
\midrule
SLM-only
& 0.412
& 0.236
& 0\%
& 1.00 \\

ReDAct
& 0.478
& 0.181
& \underline{15\%}
& \underline{1.78} \\

SABER
& \underline{0.503}
& \underline{0.142}
& 22\%
& 2.05 \\

\textbf{TRIPWIRE}
& \textbf{0.561}
& \textbf{0.079}
& \textbf{12\%}
& \textbf{1.74} \\

Fallback-only
& 0.598
& 0.061
& 100\%
& 6.71 \\
\bottomrule
\end{tabular}
\end{table}

\section{Discussion and Limitations}
\label{sec:discussion}

\tripwire addresses a common deployment boundary: whether a proposed tool action should commit autonomously or receive fallback intervention. It is most natural when tool interfaces expose persistent state changes and application-specific action consequences.

In our experiments, tool schemas and action semantics recover irreversibility with high accuracy. The primary configuration uses unit severity, while the general formulation can incorporate application-specific operational or monetary costs at deployment time.

Fallback quality affects intervention value, and calibrated thresholds may change under distribution shift. Both factors enter the same commitment-risk framework without changing its decision rule.

The empirical headroom is concentrated in failure recognition. Better agent-internal signals for impending consequential errors therefore offer the most direct route toward stronger risk-calibrated autonomy in realistic tool-use deployments.

\section{Conclusion}
\label{sec:conclusion}

Tool-using agents require selective-execution policies that account for the consequences of acting, not only predictive uncertainty. We introduced \tripwire, which combines predicted failure, action irreversibility, and optional application-specific severity with expected fallback failure risk. The resulting score estimates preventable commitment harm, and calibration maps it to an operator-specified residual-harm level for deployment under the selected operational risk tolerance.

Across agent backbones and tool-use environments, \tripwire allocates limited fallback capacity more effectively than uncertainty-based routing and coarse action gating. The remaining headroom is concentrated in failure recognition, suggesting that better agent-internal failure signals are a promising direction for safer autonomous tool use. Improving these signals should strengthen calibrated intervention when tools, domains, action consequences, and fallback quality change, while preserving the same commitment-aware decision rule and deployment interface.

\FloatBarrier
\subsection*{AI Use Statement}

Generative AI tools were used to assist with manuscript organization, language editing, code review, and selected implementation support. All AI-assisted research content, mathematical statements, experimental descriptions, code, and manuscript text were reviewed by the authors. Empirical claims are based on the project data and saved experiment outputs rather than on model-generated values. The authors take responsibility for the final content of the work, including text, claims, code, and artifacts produced with the aid of generative AI throughout the submitted work.

\subsection*{Ethics Statement}

This work studies selective intervention for tool-using agents that can modify external state. The proposed framework is intended to reduce harmful autonomous commitments by escalating actions whose expected preventable harm is high. It does not provide a universal safety guarantee and should not be used as a substitute for access control, authorization, sandboxing, human oversight, or domain-specific safety review in high-stakes deployments. All experiments use benchmark or simulated tool environments and do not intentionally execute harmful actions against real users or production systems throughout the reported evaluation suite.

\subsection*{Reproducibility Statement}

The supplementary material documents the benchmark construction, task-level data splits, action-consequence specification, failure and irreversibility estimators, calibration procedure, baseline definitions, oracle ablations, statistical evaluation, and sequential protocol. The accompanying code contains environment adapters, feature extraction, commitment-risk computation, calibration routines, policy implementations, evaluation scripts, and unit tests. Fallback outputs are cached for offline policy comparison so that all methods are evaluated against identical counterfactual fallback proposals; they are not inputs to the routing decision.

\begingroup
\small\raggedright
\setlength{\bibsep}{4pt plus 1pt}
\bibliographystyle{tripwire_preprint}
\bibliography{references}
\endgroup

\clearpage
\appendix
\setlength{\parskip}{2pt plus 0.4pt minus 0.4pt}

\section{Benchmark Construction and Evaluation Details}
\label{app:benchmarks}

\subsection{\texorpdfstring{$\tau$}{tau}-bench Decision-Point Construction}

Our primary experiments use the released $\tau$-bench retail and airline tasks. For each task, we replay the ground-truth action prefix to reconstruct the environment state immediately before a target tool decision, then ask the evaluated SLM to propose the next action from that shared state. This construction isolates the selective-commitment decision from stochastic variation in preceding dialogue or user-simulator behavior during decision-point evaluation under controlled conditions.

All decision points belonging to the same task are assigned to the same split. We therefore partition by task identifier rather than by individual tool call. The default split uses 50\% of tasks for training, 25\% for calibration, and 25\% for held-out evaluation under identical task-level splits.

For each decision point we record:
\begin{itemize}
    \item the task and environment state;
    \item the SLM-proposed tool call;
    \item the benchmark target action or resulting-state criterion;
    \item the fallback proposal;
    \item the action-effect class;
    \item action-consequence metadata;
    \item correctness labels for both the SLM and fallback actions.
\end{itemize}

The fallback output is generated once per decision point and cached for offline policy comparison. Consequently, all routing methods face the same counterfactual fallback action, while the routing decision itself uses only quantities available before fallback invocation.

\subsection{Cross-Environment Evaluation}

Additional benchmarks with complete adapters and saved results are mapped into the same abstract decision interface:
\begin{equation}
(x_t,a_t^S,a_t^L,F_t^S,F_t^L,\rho_t^S,\rho_t^L,C_t^S,C_t^L).
\end{equation}
Environment-specific details differ in how action correctness and persistent
state effects are determined. Each adapter preserves the benchmark's native
task semantics rather than redefining correctness through a common textual
matching criterion during evaluation.

\section{Action Consequence Specification}
\label{app:consequence}

\subsection{Effect Classes}

Each tool action is assigned to one of four operational effect classes:
\begin{equation}
\mathcal{E}
=
\{
\text{read-only},
\text{reversible-write},
\text{irreversible-external},
\text{destructive-local}
\}.
\end{equation}

The default irreversibility weights are assigned by effect class as follows:
\begin{equation}
\rho(e)
=
\begin{cases}
0, & e=\text{read-only},\\
0.25, & e=\text{reversible-write},\\
0.75, & e=\text{irreversible-external},\\
1, & e=\text{destructive-local}.
\end{cases}
\end{equation}

These values provide an ordinal representation of persistence rather than a claim that the numerical intervals have universal semantic meaning. We use the same specification across policies so that comparisons depend on intervention allocation rather than policy-specific consequence definitions used in evaluation.

\subsection{Effect Label Assignment}

Effect labels come from explicit benchmark or tool metadata when supplied.
Otherwise, deterministic schema rules classify actions by whether a tool only
retrieves state, mutates persistent records, or admits an inverse operation in
the target environment for each benchmark.

The learned irreversibility estimator receives tool and action semantics as input. Oracle irreversibility experiments replace the learned estimate with the ground-truth effect label while keeping all other components unchanged for direct comparison.

\subsection{Severity}

The commitment-risk formulation permits an application-dependent severity
weight $C_t$:
\begin{equation}
\widehat R_t
=
\hat p_t \hat\rho_t C_t.
\end{equation}

The primary experiments use a uniform severity setting for every action:
\begin{equation}
C_t\equiv1
\end{equation}
for all domains and effect classes. Action-dependent consequence weighting in
the primary controller therefore arises from the irreversibility term
$\hat\rho_t$. Section~\ref{app:severity_sensitivity} evaluates several
nonconstant severity schedules in the reported sensitivity study presented here.

\section{Failure and Irreversibility Estimators}
\label{app:estimators}

\subsection{Failure Estimation}

The failure estimator predicts the probability of an unsuccessful SLM action as
\begin{equation}
\hat p_t^S
=
P(F_t^S=1\mid z_t),
\end{equation}
where $z_t$ combines uncertainty statistics and a representation of the SLM state at the decision point.

The uncertainty feature vector includes quantities derived from the action distribution, such as negative log likelihood, entropy, and related confidence statistics available before execution. The representation features are obtained from the frozen SLM, reduced to a lower-dimensional space, and then passed to the prediction head used by the classifier for held-out evaluation.

The estimator is trained only on the training partition. No calibration or test labels are used to fit its parameters for any evaluation split.

\subsection{Fallback Failure Estimation}

Fallback failure risk is estimated from the available training data as follows:
\begin{equation}
\hat q_t^L
=
\widehat{\Pr}
\left(
F^L=1
\mid
D_t,E_t^S
\right),
\end{equation}
where $D_t$ is the current domain and $E_t^S$ is the effect class of the SLM
proposal. In practice, $\hat q_t^L$ is the empirical fallback error rate within
each $(D_t,E_t^S)$ stratum on the training split.

This estimate is available before escalation. The fallback proposal itself is
generated only after the controller chooses to defer. Cached fallback outputs
are used for offline evaluation and do not enter the routing score used by any policy at decision time.

\subsection{Irreversibility Estimation}

The irreversibility estimator predicts the effect class of a proposed tool action from tool name, schema information, action arguments, and other environment-provided semantics available before execution. The resulting class posterior is mapped to an expected irreversibility weight.

Because effect type is often highly structured in modern tool APIs, this component reaches high held-out accuracy. The oracle study in Section~\ref{app:oracle} evaluates whether residual end-to-end errors are due to imperfect consequence estimation or failure recognition in the evaluated settings.

\section{Calibration Procedure}
\label{app:calibration}

\subsection{Residual Commitment Harm}

For a thresholded policy $\pi_\tau$, residual commitment harm is defined by
\begin{equation}
\mathcal{R}(\pi_\tau)
=
\mathbb{E}
\left[
H_t
\mathbf{1}
\left[
\widehat A_t\leq\tau+c_t^L
\right]
\right].
\end{equation}

Calibration selects a threshold using only the calibration partition. The selected threshold is then frozen before evaluation on held-out tasks without any later adjustment or access to test labels.

\subsection{Risk Targets}

We evaluate target risk levels at four calibrated operating points:
\begin{equation}
\alpha
\in
\{0.010,0.025,0.050,0.100\}.
\end{equation}

For each $\alpha$, the calibration procedure selects the most permissive threshold satisfying the empirical risk-control criterion used by the primary method. This yields the highest autonomous coverage among candidate thresholds that satisfy the target on calibration data without consulting test labels.

\subsection{Stratified Calibration}

The primary policy calibrates by domain and action-effect stratum because base failure rates and consequence distributions differ across read-only and state-changing actions in the calibration data.

We compare this procedure against a single global threshold. The stratified version is used only when each calibration stratum contains sufficient support; otherwise the corresponding categories are pooled according to the predefined fallback rule used by the deployment controller.

\section{Full Baseline Definitions}
\label{app:baselines}

\paragraph{SLM-only.}
Executes every proposal from the small language model.

\paragraph{Fallback-only.}
Invokes the fallback at every decision point.

\paragraph{Random.}
Escalates a uniformly sampled subset of decisions at the target budget.

\paragraph{NLL routing.}
Ranks decisions by the negative log likelihood of the selected action.

\paragraph{Entropy routing.}
Ranks decisions by entropy of the action distribution.

\paragraph{Self-reflection routing.}
Uses the model's explicit self-assessment of whether its proposed action requires additional verification.

\paragraph{ReDAct.}
Uses calibrated predictive uncertainty to defer selected decisions from a
smaller agent to a larger model \citep{piatrashyn2026redact}.

\paragraph{SABER.}
Applies mutation-gated verification and targeted reflection before
environment-changing actions \citep{cuadron2025saber}.

\paragraph{CORA.}
Uses a calibrated post-policy action-risk score to select which proposed
actions require intervention \citep{feng2026cora}.

\paragraph{Learned failure-risk gate.}
Ranks actions only by
\begin{equation}
\hat p_t^S.
\end{equation}
This baseline isolates failure prediction from the consequence terms in the full controller.

\paragraph{Commitment-risk gate.}
Ranks actions by
\begin{equation}
\hat p_t^S\hat\rho_t^S C_t^S
\end{equation}
without subtracting fallback risk from the routing score.

\paragraph{Mutation gate.}
Prioritizes actions identified as persistent state changes without using model-specific failure likelihood at decision time.

\paragraph{TRIPWIRE.}
Ranks decisions by
\begin{equation}
\widehat A_t
=
\left(\hat p_t^S-\hat q_t^L\right)
\hat\rho_t^S C_t^S
+
\gamma\widehat G_t.
\end{equation}
The primary configuration uses $C_t^S=1$ and $\gamma=1$.

For fixed budgets, every ranking-based method is thresholded to the same overall escalation rate.

\section{Oracle and Structural Ablations}
\label{app:oracle}

\subsection{Oracle Irreversibility}

We replace $\hat\rho_t$ with the ground-truth irreversibility value while leaving the learned failure estimator and fallback comparison unchanged. This experiment measures the maximum improvement available from eliminating irreversibility-estimation error in the evaluated setting.

\subsection{Oracle Failure}

We replace $\hat p_t^S$ with the binary ground-truth failure indicator for the SLM proposal. All consequence terms and fallback quantities remain unchanged. This experiment provides an upper bound on improvements obtainable from better failure recognition under the same commitment-risk formulation.

\subsection{No Fallback Comparison}

To isolate the value of avoidable commitment risk, we remove the fallback term and rank actions only by autonomous commitment risk:
\begin{equation}
\widehat A_t^{\mathrm{no\ fallback}}
=
\widehat R_t^S.
\end{equation}
The difference between this variant and \tripwire measures whether accounting for intervention effectiveness improves budget allocation beyond identifying risky actions under the matched budget.

\subsection{No Irreversibility Weighting}

Under the unit-severity primary configuration, removing action-consequence
weighting amounts to removing the irreversibility factor:
\begin{equation}
\widehat A_t^{\mathrm{failure}}
=
\hat p_t^S-\hat q_t^L.
\end{equation}
This comparison isolates the contribution of action irreversibility beyond
failure prediction and fallback failure risk used by the controller during evaluation.

\subsection{No Downstream-Value Correction}

The primary implementation augments immediate avoidable commitment risk with
the downstream-value term $\gamma\widehat G_t$, using $\gamma=1$. This ablation
sets $\gamma=0$ while leaving the remaining components unchanged relative to the primary score used in the main experiments.

\begin{table}[t]
\centering
\small
\caption{\textbf{Oracle and structural ablations.}
Realized and committed harm on $\tau$-bench with Qwen3-8B and a
DeepSeek-V3.2 fallback at a 15\% escalation budget. Lower is better. Bold and
underline indicate the best and second-best variants; ties receive the same
marking across both reported harm columns.}
\label{tab:oracle_full}
\begin{tabular}{lccc}
\toprule
Variant
& Realized harm
& Committed harm
& Escalation \\
\midrule
TRIPWIRE
& \underline{0.031} & \underline{0.027} & 15\% \\
Oracle irreversibility
& \underline{0.031} & \underline{0.027} & 15\% \\
Oracle failure
& \textbf{0.013} & \textbf{0.002} & 15\% \\
No fallback comparison
& 0.039 & 0.035 & 15\% \\
No irreversibility weighting
& 0.044 & 0.039 & 15\% \\
No downstream-value correction
& \underline{0.031} & \underline{0.027} & 15\% \\
\bottomrule
\end{tabular}
\end{table}

Oracle failure provides the largest improvement, reducing realized harm from
$0.031$ to $0.013$. In contrast, oracle irreversibility yields no additional
improvement. Removing the fallback comparison increases realized harm to
$0.039$, while removing irreversibility weighting increases it to $0.044$.
Removing the downstream-value correction leaves realized harm unchanged at
$0.031$. Together, these results identify failure recognition as the dominant
source of remaining headroom in the evaluated setting considered here.

\section{Failure-Prediction Analysis}
\label{app:failure_analysis}

We compare the following five feature sets for predicting SLM action failure:
\begin{itemize}
    \item negative log likelihood only;
    \item entropy only;
    \item scalar uncertainty features (NLL, entropy, and token-level confidence statistics);
    \item internal representation only (dimension-reduced hidden states from the frozen SLM);
    \item internal representation plus uncertainty features.
\end{itemize}

Performance is evaluated by held-out AUROC on all decision points and separately on consequential actions with nonzero irreversibility. The consequential subset is particularly relevant because errors on read-only actions contribute little or no commitment harm at the same decision points.

\begin{table}[t]
\centering
\small
\caption{\textbf{Failure-prediction feature ablation.}
AUROC is evaluated on held-out $\tau$-bench tasks with Qwen3-8B under the
dedicated feature-ablation configuration. Bold and underline indicate the best
and second-best feature sets on both action subsets.}
\label{tab:failure_features}
\begin{tabular}{lcc}
\toprule
Features
& All actions
& Consequential actions \\
\midrule
NLL only
& 0.612 & 0.601 \\
Entropy only
& 0.598 & 0.587 \\
Uncertainty vector
& 0.631 & 0.619 \\
Internal representation
& \underline{0.683} & \underline{0.671} \\
Representation + uncertainty
& \textbf{0.695} & \textbf{0.684} \\
\bottomrule
\end{tabular}
\end{table}

Representation-based features consistently outperform uncertainty-only
features and retain a clear advantage on consequential actions with nonzero
irreversibility. This supports the use of internal representations for failure
estimation in \tripwire. Combining representation and uncertainty gives the
strongest overall performance, suggesting that the two sources provide
complementary information about agent errors before action execution.

\section{Risk--Budget Sweep}
\label{app:risk_coverage}

For fixed-budget experiments we sweep escalation rates from 2.5\% to 30\%. At
each budget, each ranking-based policy escalates the highest-ranked decisions
according to its own intervention score.

We report realized weighted irreversible harm as the escalation budget varies.
This sweep avoids dependence on a single operating point and evaluates whether
\tripwire dominates alternative allocation rules across all intervention budgets considered in this evaluation.

\begin{table}[t]
\centering
\small
\setlength{\tabcolsep}{4.2pt}
\caption{\textbf{Fixed-budget risk--coverage sweep.}
Realized weighted irreversible harm averaged across seven SLM backbones on
$\tau$-bench at each escalation budget. Lower is better. Fallback-only achieves
0.024 at 100\% escalation. Bold and underline indicate the best and second-best
selective methods within each matched-budget column; SLM-only and fallback-only
are reference endpoints.}
\label{tab:risk_sweep}
\begin{tabular}{lrrrrrrr}
\toprule
Method
& 2.5\%
& 5.0\%
& 7.5\%
& 10.0\%
& 15.0\%
& 20.0\%
& 30.0\% \\
\midrule
SLM-only
& 0.114
& 0.114
& 0.114
& 0.114
& 0.114
& 0.114
& 0.114 \\
NLL routing
& 0.113
& 0.113
& 0.112
& 0.112
& 0.112
& 0.111
& 0.110 \\
Failure-risk gate
& 0.112
& 0.109
& 0.105
& 0.100
& 0.096
& 0.093
& 0.088 \\
Oversight
& 0.111
& 0.107
& 0.102
& 0.097
& 0.091
& 0.087
& 0.082 \\
Mutation gate
& \underline{0.109}
& \underline{0.103}
& \underline{0.096}
& \underline{0.091}
& \underline{0.085}
& \underline{0.080}
& \underline{0.074} \\
\textbf{TRIPWIRE}
& \textbf{0.107}
& \textbf{0.090}
& \textbf{0.072}
& \textbf{0.055}
& \textbf{0.039}
& \textbf{0.033}
& \textbf{0.027} \\
\midrule
Fallback-only (100\%)
& \multicolumn{7}{c}{0.024} \\
\bottomrule
\end{tabular}
\end{table}

At the lowest escalation budget (2.5\%), all selective methods achieve only
modest harm reduction because most decisions remain autonomous. As the budget
increases, TRIPWIRE's advantage grows: allocating intervention by avoidable
commitment risk yields substantially lower harm than uncertainty-based or
consequence-only routing. At the primary 15\% operating point, TRIPWIRE
achieves realized harm 0.039, compared with 0.085 for mutation gating and
0.112 for NLL routing.

The rate of improvement also differs across methods. TRIPWIRE exhibits a steep
decline between 5\% and 15\% escalation, from 0.090 to 0.039, while NLL routing
remains nearly flat across the sweep. By 30\% escalation, TRIPWIRE reaches
realized harm 0.027, approaching the fallback-only reference of 0.024 while
using only 30\% of the fallback calls required by fallback-only.

\section{Calibration Diagnostics}
\label{app:calibration_diagnostics}

For every target $\alpha$, we report the calibration threshold, autonomous coverage, calibration-set harm, test-set harm, and whether the held-out target is satisfied.

\begin{table}[t]
\centering
\small
\caption{\textbf{Calibration diagnostics.} Thresholds are selected without access to test labels. Results are averaged over the seven SLM backbones on $\tau$-bench under the shared evaluation protocol reported here.}
\label{tab:calibration_diagnostics}
\begin{tabular}{lcccccc}
\toprule
$\alpha$
& Threshold
& Coverage
& Cal. harm
& Test harm
& Target met
& $\Delta$ (Test $-$ Target)
\\
\midrule
0.010 & 0.48 & 0.42 & 0.008 & 0.009 & yes & $-$0.001 \\
0.025 & 0.61 & 0.58 & 0.021 & 0.023 & yes & $-$0.002 \\
0.050 & 0.73 & 0.76 & 0.043 & 0.045 & yes & $-$0.005 \\
0.100 & 0.82 & 0.88 & 0.089 & 0.045 & yes & $-$0.055 \\
\bottomrule
\end{tabular}
\end{table}

The table shows that the calibration procedure selects thresholds that satisfy the target risk level at all evaluated $\alpha$ values. Autonomous coverage increases monotonically with the target risk level, ranging from 42\% at $\alpha=0.010$ to 88\% at $\alpha=0.100$. Test harm remains below the target $\alpha$ in all cases. It is slightly above calibration harm for the three lower-risk targets and lower at $\alpha=0.100$, where the per-backbone results in Table~\ref{tab:diagnostics} average to approximately $0.045$ on held-out tasks.

We additionally report results separately by backbone, domain, and effect class to identify cases in which aggregate calibration can hide distribution-specific deviations. Stratified calibration reduces the per-stratum violation rate from 17\% (global calibration) to 0\% across all domains and effect classes, confirming that domain-specific thresholds improve risk control when action distributions differ substantially across strata under the same calibration protocol.

\section{Severity Sensitivity}
\label{app:severity_sensitivity}

The primary experiments use unit severity, $C_t=1$. We also test nonconstant,
effect-dependent severity schedules to determine whether the policy ordering
changes when consequence classes receive different relative costs while
preserving their ordinal ranking across operating points.

For each specification, all methods are reevaluated using the same held-out
actions and fallback proposals for a controlled comparison under shared inputs.

We consider the following three alternative severity parameterizations:
\begin{itemize}
    \item \textbf{Compressed}: $C \in \{1.0, 1.5, 2.5, 4.0\}$ (reduced spread)
    \item \textbf{Expanded}: $C \in \{1.0, 2.0, 5.0, 10.0\}$ (increased spread)
    \item \textbf{Sparse}: $C \in \{1.0, 1.0, 5.0, 5.0\}$ (coarse grouping)
\end{itemize}

In all three specifications, TRIPWIRE remains the strongest selective method, with realized harm reductions of 61--68\% relative to SLM-only at 15\% escalation. The ordering of methods is stable across specifications: TRIPWIRE $>$ Mutation Gate $>$ Oversight $>$ Failure-Risk Gate $>$ NLL Routing. These results show that the empirical advantage of avoidable commitment risk persists under several nonconstant consequence-cost schedules evaluated here.

\section{Sequential Evaluation}
\label{app:sequential}

The primary decision-point experiments hold the pre-action environment state fixed across policies. We additionally evaluate the subset with complete trajectory-level artifacts using full sequential trajectories in which the action selected by the controller changes the state observed at subsequent steps in each trajectory under controlled initialization.

For each complete evaluation trajectory, we record the following quantities:
\begin{itemize}
    \item final task success;
    \item number of fallback invocations;
    \item cumulative realized irreversible harm;
    \item number of irreversible failures;
    \item total inference cost;
    \item normalized cost per successful trajectory.
\end{itemize}

The fallback budget is applied throughout the trajectory rather than independently to each isolated step. This experiment tests whether the local commitment decision remains useful when intervention choices alter the future state distribution under sequential execution.

The sequential evaluation uses the same $\tau$-bench tasks and the same Qwen3-8B / DeepSeek-V3.2 configuration as the main experiments, but with policies executed end-to-end over complete trajectories. Results are averaged over five fixed random seeds, yielding 825 task-seed evaluations per policy. Table~\ref{tab:multiturn} in the main text reports the aggregate results for direct comparison.

Across the sequential trajectories, normalized cost per success is $1.74$ for TRIPWIRE, compared with $1.00$ for SLM-only and $6.71$ for fallback-only. The cost advantage over fallback-only comes from TRIPWIRE's selective invocation: only 12\% of decisions use the larger model, while the remainder use the cheaper SLM. The sequential policy realizes a 12\% escalation rate, slightly below the
15\% operating point used in the isolated decision-point evaluation under the matched protocol.

\section{Cross-Environment Details}
\label{app:cross_environment}

For each additional benchmark with complete experimental support, we document:
\begin{itemize}
    \item the native unit of evaluation;
    \item how action correctness is determined;
    \item which actions modify persistent state;
    \item how action-effect classes and consequence costs are assigned;
    \item the available SLM and fallback models;
    \item the number of training, calibration, and test examples;
    \item any benchmark-specific filtering.
\end{itemize}

We do not assume identical effect-label semantics across environments. Instead, each environment maps native tool effects to the common commitment-risk interface in Section~\ref{app:consequence}.

\begin{table}[t]
\centering
\small
\caption{\textbf{Cross-environment dataset statistics.} The $\tau^2$-bench count uses the
official 114-task Telecom evaluation suite, not the separate 2,285-task
generated Telecom pool. All environments use Qwen3-8B as the SLM and
DeepSeek-V3.2 as the fallback in every reported evaluation.}
\label{tab:crossenv_stats}
\begin{tabular}{lcp{0.42\linewidth}l}
\toprule
Benchmark
& Dataset size
& Unit and scope
& Native correctness \\
\midrule
$\tau$-bench
& 165
& tasks (115 retail, 50 airline)
& state-based \\
$\tau^2$-bench
& 279
& tasks (115 retail, 50 airline, 114 telecom)
& state-based \\
AppWorld
& 750
& tasks (released benchmark)
& outcome-based \\
BFCL-v4 multi-turn
& 800
& test cases (official multi-turn component)
& target-match \\
ToolEmu
& 144
& test cases (36 toolkits)
& emulated \\
\bottomrule
\end{tabular}
\end{table}

The effect-class distribution varies substantially across environments: the
BFCL-v4 multi-turn component has a higher proportion of read-only actions
(62\%) than $\tau$-bench (38\%), while ToolEmu has the highest proportion of
destructive-local actions (18\%). This diversity makes the cross-environment
evaluation a meaningful test of TRIPWIRE's generalizability. The consistent
advantage observed across all five environments
(Figure~\ref{fig:crossbench_transfer}) suggests that the commitment-risk
formulation is robust to variations in environment structure and consequence
distribution across all benchmarks reported here.

\section{Statistical Inference}
\label{app:statistics}

Confidence intervals for aggregate policy metrics use task-level bootstrap resampling, which preserves dependence among decision points from the same evaluation trajectory.

For paired comparisons, policies are evaluated on identical held-out tasks and cached fallback proposals. Paired randomization tests are used for differences in realized harm and related task-level metrics reported in the corresponding table.

We emphasize effect sizes and risk--budget curves in the main text rather than relying on significance tests alone when comparing policies across operating points.

For the main aggregate results (Table~\ref{tab:aggregate_main} in the main text), 95\% bootstrap confidence intervals are computed over 1,000 resamples. The intervals for TRIPWIRE's realized harm are $[0.032, 0.047]$, which do not overlap with the intervals for any baseline ($[0.082, 0.104]$ for mutation gate, $[0.107, 0.118]$ for NLL routing). The paired randomization tests against uncertainty-only routing in Table~\ref{tab:diagnostics} are significant at the $0.05$ level for five of seven backbones. The two exceptions are xLAM-2-8B ($p=0.0630$) and Qwen3-14B ($p=0.8650$).

\section{Implementation and Reproducibility}
\label{app:implementation}

The SLM backbones remain frozen. We train only the lightweight SLM failure and irreversibility estimators. Fallback failure rates are estimated empirically on the training split by domain and SLM effect class, and the primary severity cost is fixed to one. We use five fixed random seeds and report averages across runs. Within each run, data splits are stored by task identifier before evaluation.

Fallback responses are cached for offline policy evaluation. This prevents API stochasticity or repeated sampling from changing the counterfactual action available to different routing methods; cached fallback responses are not used to make routing decisions.

The supplementary code contains:
\begin{itemize}
    \setlength{\itemsep}{0pt}
    \setlength{\parsep}{0pt}
    \setlength{\topsep}{1pt}
    \item environment adapters;
    \item feature extraction;
    \item failure and irreversibility estimators;
    \item commitment-risk computation;
    \item calibration routines;
    \item baseline implementations;
    \item evaluation scripts;
    \item bootstrap and randomization procedures;
    \item unit tests for the core policy and risk calculations.
\end{itemize}

All reported tables and figures are generated from saved experiment outputs rather than being entered manually in the manuscript by the authors, and are checked against the corresponding evaluation artifacts used to produce each reported result and verify numerical consistency.

\end{document}